%% file: main.tex
\documentclass[runningheads,envcountsect]{llncs}

\input{preamble}

\begin{document}

\title{On Counterfactual Explanations and Adversarial Examples for Set-Valued Classifiers}
\titlerunning{Counterfactuals and Adversarials for Set-Valued Classifiers}

\author{Victor F. Lopes de Souza\inst{1} \inst{2} \and Abdelhak Imoussaten\inst{2} \and Christophe Marsala\inst{3}}

\institute{
LIRMM, Université de Montpellier, CNRS, Montpellier, France\\
\email{victor-fernando.lopes-de-souza@umontpellier.fr}
\and
SyCoIA, IMT Mines Alès, Alès, France\\
\email{abdelhak.imoussaten@mines-ales.fr}
\and
Sorbonne Université, CNRS, LIP6, UMR-7606, Paris, France\\
\email{christophe.marsala@lip6.fr}
}

\maketitle

\newcommand{\victor}[1]{{\color{orange}Victor: #1}}
\newcommand{\abdelhak}[1]{{\color{gray} Abdelhak: #1}}
\newcommand{\chriscom}[1]{{\color{blue}Christophe: #1}}

\begin{abstract}
Counterfactual explanations and adversarial examples are established tools for understanding and evaluating machine learning classifiers. Counterfactual explanations address ``why'' questions by identifying minimal input changes that alter predictions, while adversarial examples expose vulnerabilities by fooling models into incorrect outputs. Although both concepts are well-studied for point-prediction classifiers, extending them to set-valued classifiers, which output subsets of classes to express epistemic uncertainty, poses new challenges. In particular, set-valued predictions allow for multiple meaningful contrastive questions beyond simply asking about alternative classes. We propose a general framework for counterfactual explanations in this setting, based on foiled predicates that specify conditions the current prediction fails to satisfy. We also extend adversarial examples to set-valued classifiers, distinguishing between possible adversarial examples, which introduce uncertainty about the true class, and certain adversarial examples, which guarantee misclassification. We illustrate our framework with examples from medical diagnosis and experiments on the Fashion MNIST dataset.

\end{abstract}

\begin{quote}
\small
This preprint is based on the authors' manuscript before peer review.
The Version of Record of this
contribution is published in
\emph{Information Processing and Management of Uncertainty in Knowledge-Based Systems}
(IPMU 2026, Proceedings, Part II), and is available online at
\par\noindent
\mbox{\url{https://doi.org/10.1007/978-3-032-28997-1_31}}.
\end{quote}

\input{sections/intro}
\input{sections/preliminaries}
\input{sections/counterfactual_explanations}

\input{sections/adversarial}
\input{sections/conclusion}

\bibliographystyle{splncs04}
\bibliography{bib}

\end{document}

%% file: preamble.tex
\usepackage[T1]{fontenc}
\usepackage{tikz}
\usepackage{cite}
\usepackage{nicefrac}
\usepackage{multirow}
\usepackage{amsmath,amssymb,amsfonts}
\usepackage{algorithmic}

\usepackage{hyperref}
\usepackage{enumitem}
\usepackage{indentfirst}

\usepackage{comment}
\usepackage{graphicx}
\usepackage{textcomp}
\usepackage{xcolor}

\usepackage{placeins}
\usepackage{subcaption}

\usepackage{tcolorbox}
\tcbuselibrary{theorems}

\newtcbtheorem[]{examples-base}{Example I, Set-Valued Classifier}%
{colback=white,colframe=black,fonttitle=\bfseries}{ex}
\newtcbtheorem[]{examples}{Example I, Scenario}%
{colback=white,colframe=black,fonttitle=\bfseries}{ex}

\usepackage[normalem]{ulem}

\def\BibTeX{{\rm B\kern-.05em{\sc i\kern-.025em b}\kern-.08em
    T\kern-.1667em\lower.7ex\hbox{E}\kern-.125emX}}

%% file: sections/intro.tex
\section{Introduction}
\label{sec:intro}

There is an increasing need to understand decisions issued from Machine Learning (ML) models, which motivates the field of Explainable Artificial Intelligence (XAI) \cite{doshi-velezRigorousScienceInterpretable2017}. A natural way to provide explanations to some event $P$ is by answering why-questions, i.e. of the form ``Why $P$?'' \cite{brombergerWhyQuestions1966}. Cognitive science suggests that answers to such questions are typically contrastive: we always explain an observed fact $P$ relative to a \emph{foil} $Q$, i.e., an alternative event that did not occur \cite{hiltonConversationalProcessesCausal1990,liptonContrastiveExplanation1990}. These explanations, addressing questions of the form ``Why $P$ rather than $Q$?'', are called \textbf{contrastive explanations} \cite{millerExplanationArtificialIntelligence2018}.

In the context of ML models for classification tasks, \textbf{counterfactual explanations} \cite{wachterCounterfactualExplanationsOpening2018} instantiate this contrastive approach by reformulating questions like ``Why is the model's prediction for instance $x$ equal to $\omega$ rather than $\omega'$?'' into ``What is the smallest change to the features of $x$ that would make the model predict label $\omega'$?'' \cite{guidottiCounterfactualExplanationsHow2024}. Such a counterfactual is an instance $x'$ that is close to $x$ and for which the model's predicted class is $\omega'$ instead of $\omega$. The counterfactual explanation is then obtained by minimizing the distance between $x$ and $x'$ \cite{freieslebenIntriguingRelationCounterfactual2022}.

\textbf{Adversarial examples} were proposed to highlight how vulnerabilities of ML models can be exploited by malicious adversaries \cite{szegedyIntriguingPropertiesNeural2014}. They are synthetically generated instances that resemble real data but are misclassified by a trained ML model \cite{freieslebenIntriguingRelationCounterfactual2022}.
Counterfactual Explanations and Adversarial Examples relate closely. The algorithms are frequently similar as obtaining them relies on solving the same optimization problem. Some works state even that an Adversarial Example can be described as ``a counterfactual by a different name'' \cite{wachterCounterfactualExplanationsOpening2018}.

While counterfactual explanations and adversarial examples have proven valuable for point-prediction classifiers, real-world ML systems often face epistemic uncertainty---lack of knowledge that can make single-class predictions unreliable. To address this, \textbf{set-valued classifiers} output subsets of classes rather than a single one, explicitly representing situations where the available evidence does not support a definitive classification \cite{imoussatenCautiousClassificationBased2022}. A subset output is interpreted as a disjunctive set of possible classes: the true class is known to belong to the subset but is not precisely identified \cite{cousoStatisticalReasoningSetvalued2014}. Extending counterfactual explanations and adversarial examples to set-valued classifiers raises new challenges. Unlike the point-prediction case where foils are simply alternative labels, set-valued classifiers admit multiple meaningful contrastive questions for a given prediction \cite{zhangExplainableCautiousClassifiers2023, gianiniSetBasedCounterfactualsPartial2022}. Moreover, accounting for epistemic uncertainty in explainability connects directly to the robustness requirements of ML models---the same motivation underlying the study of adversarial examples.

Some works have addressed the intersection of explainability and imprecision. In \cite{zhuRobustExplanationsUncertainty2025}, the authors propose uncertainty decomposition as a criterion for selecting explanation types: counterfactuals are preferred when aleatoric uncertainty is high, while feature-importance methods are better suited to low-uncertainty regions. In \cite{willotPrimeImplicantsVersatile}, the authors use prime implicants to provide minimal sufficient conditions for class dominance in credal classifiers, aiding the construction of contrastive explanations for set-valued models. Closely related are abductive explanations, which provide sufficient conditions for a prediction, and have been extended to set-valued classifiers using utility functions \cite{souzaExplainableEvidentialClustering2025}. Most relevant to our work are recent efforts specifically addressing counterfactual explanations for set-valued classifiers. In \cite{zhangExplainableCautiousClassifiers2023}, the author uses counterfactuals to resolve indeterminacy in set-valued classifiers by seeking the closest instance with a precise prediction. In \cite{gianiniSetBasedCounterfactualsPartial2022}, the authors propose a characterization of counterfactual explanations for partial classifiers based on set relations between factual and foiled predictions, also framing the problem as an optimization task. While these works provide important foundations, they do not cover all possible scenarios, motivating the need for a more general treatment.

This work addresses this gap by proposing a general \textbf{framework for counterfactual explanations tailored to set-valued classifiers}. Our key insight is to characterize these explanations based on foiled predicates---conditions that the factual prediction does not satisfy. This formulation is flexible enough to encompass various types of contrastive questions. We discuss six illustrative scenarios that capture different aspects of this framework and explore the relationship between counterfactual explanations and \textbf{adversarial examples in the context of set-valued classifiers}.

The rest of the paper is structured as follows. Section~\ref{sec:preliminaries} presents preliminaries on set-valued classifiers and counterfactual explanations for point-prediction classifiers. Section~\ref{sec:counterfactual_explanations} introduces our framework for counterfactual explanations for set-valued classifiers and discusses the six scenarios in detail, illustrated with hypothetical medical diagnosis examples and visual examples from the Fashion MNIST dataset. Section~\ref{sec:adversarial} explores the relationship between counterfactual explanations and adversarial examples in the context of set-valued classification. Finally, Section~\ref{sec:conclusion} concludes and outlines directions for future work. The code to generate the visual examples using a search algorithm is available at \url{github.com/victorsouza89/imprecise-counterfactual_tests}.

%% file: sections/preliminaries.tex
\section{Preliminaries}
\label{sec:preliminaries}


Let $\mathbb{X}$ be a \textbf{feature space}. 
A classification problem consists of assigning each observation $x \in \mathbb{X}$ a class from a finite set of outcomes $\Omega$. We distinguish two types of classifiers:
\begin{itemize}
\item $\mathcal{H}: \mathbb{X} \to \Omega$ is a \textbf{point-prediction classifier}.
\item $\mathcal{I}: \mathbb{X} \to 2^\Omega \setminus \{\emptyset\}$ is a \textbf{set-valued classifier}.
\end{itemize}

A set-valued prediction $\mathcal{I}(x) \subseteq \Omega$ is interpreted disjunctively as a subset of plausible classes: the true class is asserted to belong to $\mathcal{I}(x)$, but no single outcome in $\mathcal{I}(x)$ is singled out. When $|\mathcal{I}(x)| = 1$, the classifier makes point-prediction; when $|\mathcal{I}(x)| > 1$, it expresses imprecision by outputting multiple plausible classes; when $\mathcal{I}(x) = \Omega$, the classifier expresses total ignorance.

\begin{examples-base*}{Medical diagnosis}
Let $\Omega = \{\text{allergy}, \text{flu}, \text{covid}, \text{asthma}\}$ be a set of possible diagnoses and $\mathcal{I}: \mathbb{X} \to 2^\Omega$ a set-valued classifier to aid medical treatment. Consider a patient whose measurements $x$ lead to the output $\mathcal{I}(x) = \{\text{flu}, \text{asthma}\}$, indicating that the patient may have either flu or allergy, while discarding covid and asthma as implausible given the available evidence.
\end{examples-base*}

\subsection{Counterfactual explanations for point-prediction classifiers}

We now recall the counterfactual definition for point-prediction classifiers, which will serve as the foundation for our extension to set-valued classifiers in Section~\ref{sec:counterfactual_explanations}.

Let us consider that $\mathbb{X}$ is equipped with a metric $d: \mathbb{X} \times \mathbb{X} \to \mathbb{R}_{\geq 0}$. Fix a subset $X \subseteq \mathbb{X}$ of admissible counterfactual instances (e.g., $X = \mathbb{X}$ or $X$ is the training set \cite{guidottiCounterfactualExplanationsHow2024}) and let $x \in \mathbb{X}$ such that $\mathcal{H}(x) = \omega$. We call $\omega \in \Omega$ the \textbf{factual prediction} for $x$. Let $\omega' \in \Omega$ with $\omega' \neq \omega$ be a target alternative class, called the \textbf{foiled prediction} for $x$. The goal is to find the closest instance to $x$ for which the classifier predicts $\omega'$ instead of $\omega$. Formally, the \textbf{counterfactual explanation} of $x$ in $X$ for $\omega'$ is the subset $x^{\omega'} \subseteq X$ of minimizers defined by
\begin{equation}
    \label{eq:cf_point_pred}
x^{\omega'} = \arg\min_{z \in X} \big[d(x, z) \text{ such that } \mathcal{H}(z) = \omega' \big].
\end{equation}

Taking $X = \mathbb{X}$ may yield unrealistic counterfactuals, whereas restricting $X$ to observed instances can produce overly distant counterfactuals or even make the set in Equation \eqref{eq:cf_point_pred} empty, implying that no such counterfactual exists. Since plausibility and proximity are key desiderata for counterfactual explanations, selecting $X$ typically involves a trade-off. Counterfactual explanations need not be unique: if multiple minimizers exist, any of them is a valid counterfactual explanation. Moreover, to encourage diversity, some approaches relax the strict minimization requirement, e.g., by accepting instances whose distance is within an $\epsilon$ radius of the minimum.


%% file: sections/counterfactual_explanations.tex
\section{Counterfactual explanations for set-valued classifiers}
\label{sec:counterfactual_explanations}

Since set-valued predictions are subsets rather than single classs, various meaningful notions of ``alternative prediction'' can be considered. Our objective is to provide a unified framework based on predicates over set-predictions that captures all these scenarios under a single formulation.

Fix a set $X \subseteq \mathbb{X}$ and let $x \in \mathbb{X}$. We call $\mathcal{I}(x) \subseteq \Omega$ the \textbf{factual set-prediction} for $x$. The key idea is to characterize the desired alternative prediction not as a fixed target prediction, but rather as a condition (predicate) that the factual prediction does not satisfy. Let $\mathcal{P} : 2^\Omega \to \{\top, \bot\}$ be a predicate (unary relation) over set-predictions. If $\neg\mathcal{P}(\mathcal{I}(x))$ holds, we call $\mathcal{P}$ a \textbf{foiled predicate} for the instance $x$. The \textbf{counterfactual explanation} of $x$ in $X$ for the foiled predicate $\mathcal{P}$ is a class of instances defined by
\begin{equation}
    \label{eq:cf_set_valued}
x_{\mathcal{P}} = \arg\min_{z \in X} \big[d(x, z) \text{ such that } \mathcal{P}(\mathcal{I}(z)) \big].
\end{equation}

This formulation generalizes the standard counterfactual definition for point-prediction classifiers stated at Equation \eqref{eq:cf_point_pred} by replacing the constraint $\mathcal{H}(z) = \omega'$ with the more general one $\mathcal{P}(\mathcal{I}(z))$. The choice of the foiled predicate $\mathcal{P}$ determines the type of counterfactual explanation sought. The predicate $\mathcal{P}$ must be chosen such that it is foiled for $x$, i.e., $\neg\mathcal{P}(\mathcal{I}(x))$ holds; otherwise, $x$ could be a minimizer in Equation \eqref{eq:cf_set_valued} and the counterfactual explanation would be trivial.


\textbf{Scenarios, Examples and Experiments:} We illustrate our framework through six scenarios, each defined by a different foiled predicate. The first three scenarios, described in Section~\ref{sec:cf_set_valued_target_set}, fix a target foiled set-prediction $A \subseteq \Omega$ and address the following questions:
\begin{enumerate}
\item Why is the prediction \textbf{not equal to} the foiled set-prediction $A$? \label{enum:cases1_inic}
\item Why is the prediction \textbf{not including} the foiled set-prediction $A$?
\item Why is the prediction \textbf{not excluding} the foiled set-prediction $A^c$? \label{enum:cases1_fin}
\end{enumerate}
The next three scenarios, described in Section~\ref{sec:cf_set_valued_no_target_set}, depend only on the factual set-prediction:
\begin{enumerate}[resume]
\item Why is the prediction \textbf{not more precise}? \label{enum:cases2_inic}
\item Why is the prediction \textbf{not less precise}?
\item Why is the prediction \textbf{not different}? \label{enum:cases2_fin}
\end{enumerate}

\begin{figure}[p]
    \centering
    \begin{subfigure}{\textwidth}
        \centering
        \includegraphics[width=0.7\textwidth]{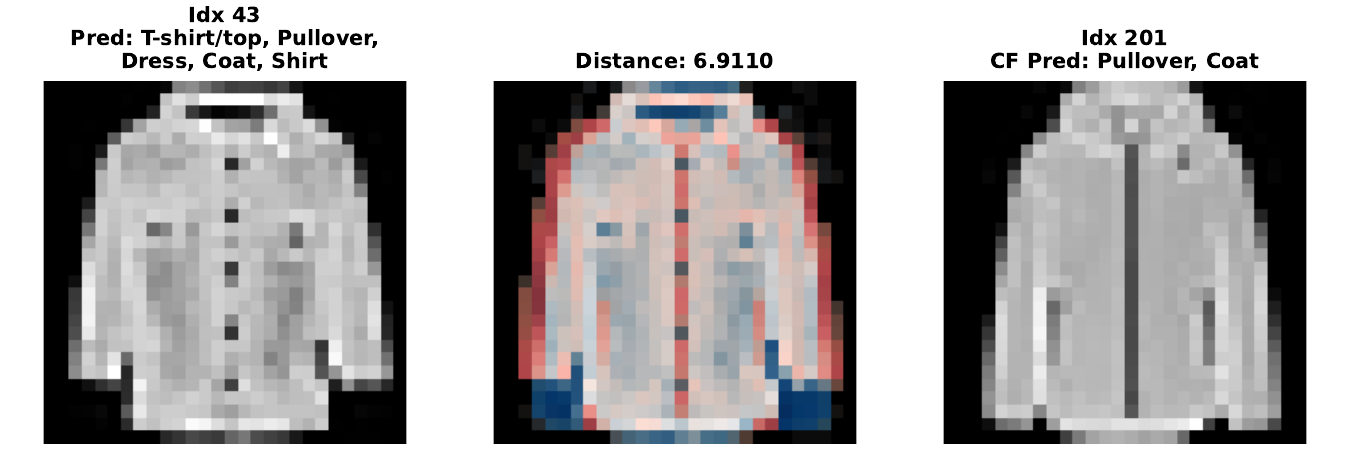}
        \caption{\small Closest instance to which the prediction is exactly the foiled $A=\{\text{Pullover}, \text{Coat}\}$, for a set-valued classifier on Fashion MNIST. The original instance (left) has factual set-prediction $\{\text{T-shirt/top}, \text{Pullover}, \text{Dress}, \text{Coat}, \text{Shirt}\}$, while the counterfactual instance (right) yields $\{\text{Pullover}, \text{Coat}\}$. The difference map (center) highlights that the original image, having buttons and being voluminous, may lead to the model's indecision. By removing the buttons and making the item less voluminous, the model discards other classes and focuses on the features characteristic of pullovers and coats.}
        \label{fig:scenario_1a}
    \end{subfigure}

    \vspace{1em}

    \begin{subfigure}{\textwidth}
        \centering
        \includegraphics[width=0.7\textwidth]{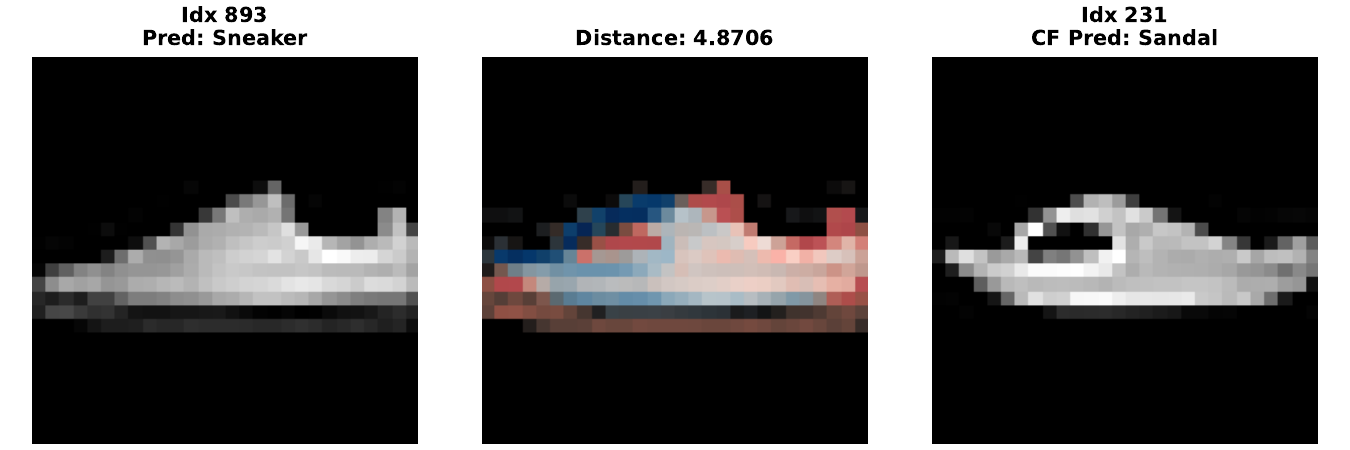}
        \caption{\small Closest instance to which the prediction is exactly the foiled $A=\{\text{Sandal}\}$, for a set-valued classifier on Fashion MNIST. The original instance (left) has factual set-prediction $\{\text{Sneaker}\}$, while the counterfactual instance (right) yields $\{\text{Sandal}\}$. The difference map (center) highlights that lowering the upper part of the shoe and introducing an opening are the main changes implying the prediction shift.}
        \label{fig:scenario_1b}
    \end{subfigure}

    \caption{Counterfactual explanations under \textbf{Scenario~1} for a set-valued classifier on Fashion MNIST.}
    \label{fig:scenario_1}
\end{figure}

\begin{figure}[p]
    \centering
    \includegraphics[width=0.7\textwidth]{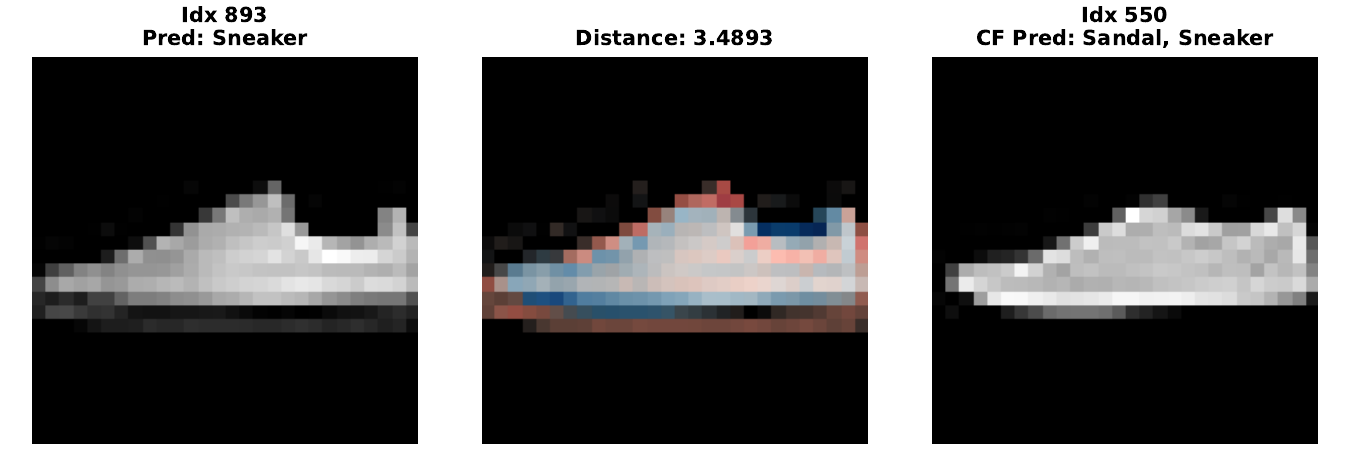}
    \caption{\small Counterfactual explanation under \textbf{Scenario~2}, closest instance to which the prediction includes the foiled set-prediction $A = \{\text{Sandal}\}$, for a set-valued classifier on Fashion MNIST. The original instance (left) has factual set-prediction $\{\text{Sneaker}\}$, while the counterfactual instance (right) yields $\{\text{Sandal}, \text{Sneaker}\}$. The difference map (center) highlights that by making the shoe slimmer is sufficient to introduce the possibility of classifying it as a sandal, while still keeping sneaker as a plausible class. Comparing to Figure~\ref{fig:scenario_1b}, we could infer that the model associates sneakers with bulkier shapes and sandals with openings. When neither feature is clearly defined, both classes remain plausible.}
    \label{fig:scenario_2}
\end{figure}

\begin{figure}[p]
    \centering
    \includegraphics[width=0.7\textwidth]{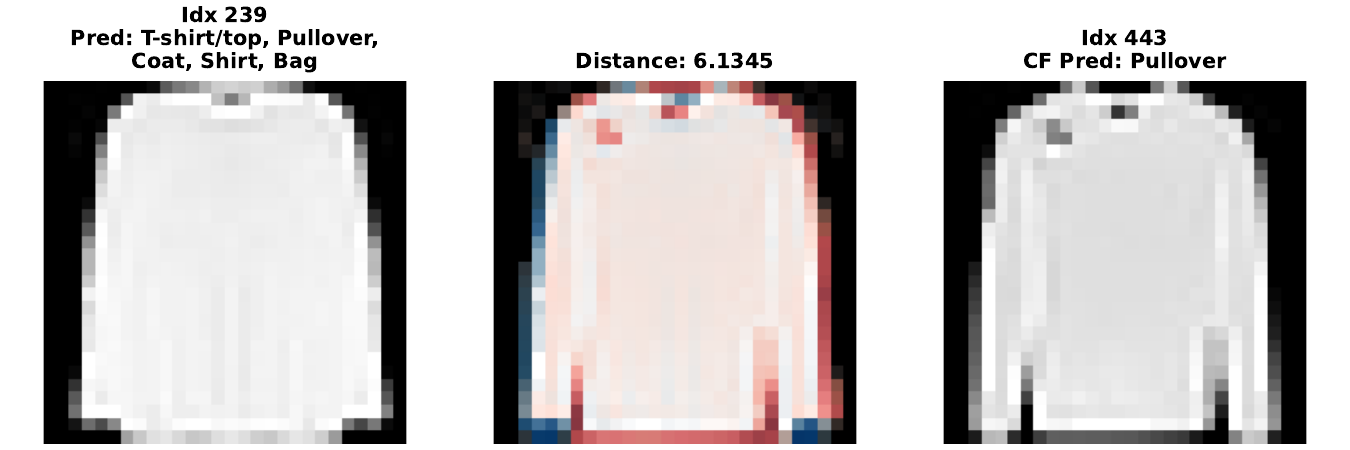}
    \caption{\small Counterfactual explanation under \textbf{Scenario~3}, closest instance to which the prediction is included in the foiled set-prediction $A = \{\text{T-shirt/top}, \text{Pullover}, \text{Coat}, \text{Shirt}\}$, for a set-valued classifier on Fashion MNIST. The original instance (left) has factual set-prediction $\{\text{T-shirt/top}, \text{Pullover}, \text{Coat}, \text{Shirt}, \text{Bag}\}$, while the counterfactual instance (right) yields $\{\text{Pullover}\}$. The difference map (center) highlights that making the item's shape better defined is sufficient to discard the bag class from the prediction, and determining it as a pullover.}
    \label{fig:scenario_3}
\end{figure}

For each scenario, we provide: (i) a hypothetical medical diagnosis example extending Example I, and (ii) a visual illustration using a set-valued classifier trained on the Fashion MNIST dataset \cite{xiaoFashionMNISTNovelImage2017} (Figures~\ref{fig:scenario_1}--\ref{fig:scenario_6}). The Fashion MNIST dataset comprises grayscale images of clothing items from 10 classes (t-shirt, trouser, pullover, dress, coat, sandal, shirt, sneaker, bag, ankle boot). We obtain the set-valued classifier by thresholding the softmax outputs of a trained neural network. Each figure displays the original instance, its counterfactual, and a difference map highlighting the relevant changes. The code is available at \url{github.com/victorsouza89/imprecise-counterfactual_tests}.

\subsection{Counterfactuals based on a target foiled set-prediction}
\label{sec:cf_set_valued_target_set}

In the first family of scenarios, we fix an alternative target subset $A \subseteq \Omega$, called the \textbf{foiled set-prediction}, and seek the closest instance whose set-prediction satisfies a particular relation with respect to $A$. This naturally leads to a family of counterfactual explanations, since any binary relation over set-predictions can induce a unary predicate $\mathcal{P}_A$.

Indeed, let ${\mathcal{R}}: 2^\Omega \times 2^\Omega \to \{\top,\bot\}$ be a binary relation and define $\mathcal{P}_A(B) \iff {\mathcal{R}}(A, B)$. The induced predicate $\mathcal{P}_A$ is a foiled predicate for $x$ if and only if $\neg{\mathcal{R}}(A, \mathcal{I}(x))$ holds.
In such cases, the counterfactual explanation can be rewritten as
\begin{equation}
    \label{eq:cf_set_valued_relation}
x^{A}_{{\mathcal{R}}} = \arg\min_{z \in X} \big[d(x, z) \text{ such that } {\mathcal{R}}(A, \mathcal{I}(z)) \big].
\end{equation}

\begin{samepage}
\subsubsection{Scenario 1: Counterfactual prediction equals the foiled set-prediction}

Let ${\mathcal{R}}(A, B) \iff A = B$. If $A \neq \mathcal{I}(x)$, then
\begin{equation}
x^{A}_{=} = \arg\min_{z \in X} \big[d(x, z) \text{ such that } A = \mathcal{I}(z) \big]
\end{equation}
and $x^{A}_{=}$ is the closest instance to $x$ for which the set-prediction equals exactly $A$ (see Figure~\ref{fig:scenario_1} for an example of counterfactual explanation). 
\end{samepage}

\begin{examples}{$\mathcal{I}(z) = \{\text{covid}, \text{flu}\}$}{scenario-1}
Let $A = \{\text{covid}, \text{flu}\}$. We are looking for the smallest change to the patient's measurements $x$ for which the diagnosis changes to the imprecise answer $\{\text{covid}, \text{flu}\}$, excluding asthma and allergy. The counterfactual example is then given by $x^{A}_{=}$ such that $\mathcal{I}(x^{A}_{=}) = \{\text{covid}, \text{flu}\}$.

This is useful when a specific treatment protocol is available for patients with exactly this diagnosis (e.g., when further tests can be applied). It highlights the features critical for the model to consider both covid and flu while excluding other diagnoses, thereby helping understand what makes the model uncertain between these two options.
\end{examples}

\begin{samepage}
\subsubsection{Scenario 2: Foiled set-prediction included in counterfactual prediction}

Let ${\mathcal{R}}(A, B) \iff A \subseteq B$. If $A \not\subseteq \mathcal{I}(x)$, then
\begin{equation}
\begin{aligned}
x^{A}_{\subseteq} &= \arg\min_{z \in X} \big[d(x, z) \text{ such that } A \subseteq \mathcal{I}(z)\big]
\end{aligned}
\end{equation}
and $x^{A}_{\subseteq}$ is the closest instance to $x$ for which the set-prediction includes all elements of $A$ (see Figure~\ref{fig:scenario_2}).
\end{samepage}

\begin{examples}{$\mathcal{I}(z) \supseteq \{\text{covid}, \text{flu}\}$}{scenario-2}
Let $A = \{\text{covid}, \text{flu}\}$. We are looking for the smallest change to the patient's measurements $x$ for which the diagnosis includes both covid and flu (possibly along with other diseases). The counterfactual example is then given by $x^{A}_{\subseteq}$ such that $\mathcal{I}(x^{A}_{\subseteq}) \supseteq \{\text{covid}, \text{flu}\}$.

This reveals the ambiguous features that lead the model to consider both covid and flu plausible, which helps understand borderline cases and identify regions where the model may be overly cautious.
\end{examples}

\begin{samepage}
\subsubsection{Scenario 3: Counterfactual prediction included in foiled set-prediction}

Let ${\mathcal{R}}(A, B) \iff A \supseteq B$. If $A \not\supseteq \mathcal{I}(x)$ (equivalently, $A^c \cap \mathcal{I}(x) \neq \emptyset$), then
\begin{equation}
\begin{aligned}
x^{A}_{\supseteq} &= \arg\min_{z \in X} \big[d(x, z) \text{ such that } A \supseteq \mathcal{I}(z) \big] \\
&= \arg\min_{z \in X} \big[d(x, z) \text{ such that } A^c \cap \mathcal{I}(z) = \emptyset\big]
\end{aligned}
\end{equation}
and $x^{A}_{\supseteq}$ is the closest instance to $x$ for which the set-prediction is included in $A$ (see Figure~\ref{fig:scenario_3}). Equivalently, this is the closest instance for which none of the classes in $A^c$ belong to the set-prediction, i.e., the model discards all classes outside $A$.
\end{samepage}

\begin{examples}{$\mathcal{I}(z) \subseteq \{\text{covid}, \text{flu}\}$}{scenario-3}
Let $A = \{\text{covid}, \text{flu}\}$. We are looking for the smallest change to the patient's measurements $x$ for which the diagnosis excludes asthma and allergy. The counterfactual example is then given by $x^{A}_{\supseteq}$ such that $\mathcal{I}(x^{A}_{\supseteq}) \subseteq \{\text{covid}, \text{flu}\}$.

This is useful when treatment protocols target patients with covid, flu, or both. It highlights the features incompatible with allergy and asthma, revealing what makes the model discard these options.
\end{examples}

\subsection{Counterfactuals not based on a target foiled set-prediction}
\label{sec:cf_set_valued_no_target_set}

We now consider the second family of scenarios, where the foiled predicate does not depend on a fixed foiled set-prediction $A$. Instead, the predicate is defined directly only in terms of the factual set-prediction $\mathcal{I}(x)$.

\begin{figure}[p]
    \centering
    \includegraphics[width=0.7\textwidth]{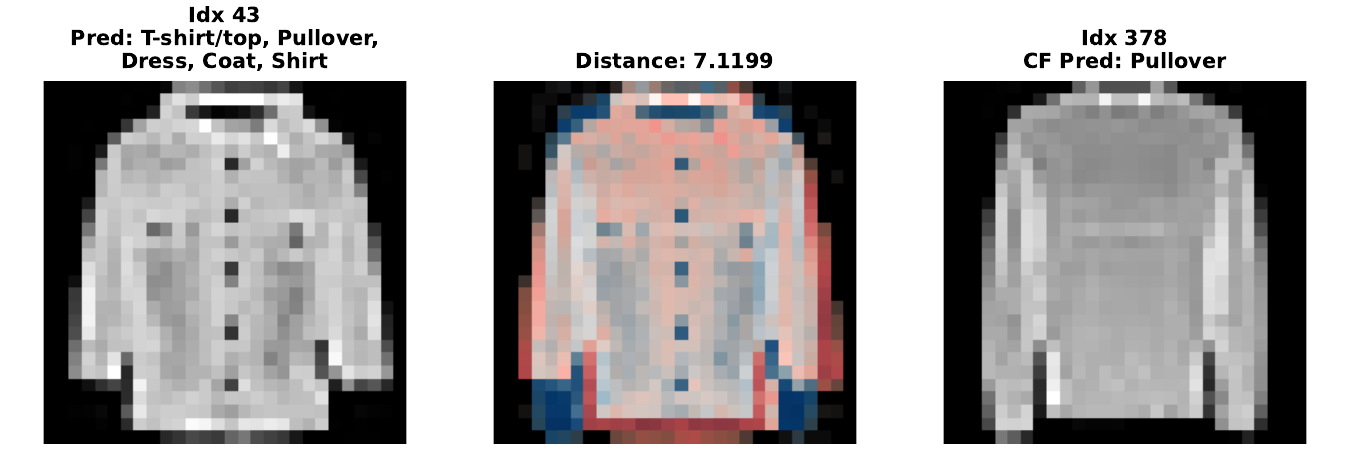}
    \caption{\small Counterfactual explanation under \textbf{Scenario~4}, closest instance to which the prediction is precise and included in the factual set-prediction, for a set-valued classifier on Fashion MNIST. The original instance (left) has factual set-prediction $\{\text{T-shirt/top}, \text{Pullover}, \text{Dress}, \text{Coat}, \text{Shirt}\}$, while the counterfactual instance (right) yields the precise prediction $\{\text{Pullover}\}$. The difference map (center) highlights that, for solving indeterminacy, removing features that may suggest other classes (like the buttons, pockets and collar details) and reshaping the sleeves is effective.}
    \label{fig:scenario_4}
\end{figure}

\begin{samepage}
\subsubsection{Scenario 4: Precise prediction within factual set-prediction}

If $|\mathcal{I}(x)| > 1$, let $\mathcal{P}(B) \iff |B| = 1 \text{ and } B \subseteq \mathcal{I}(x)$. Then
\begin{equation}
\begin{aligned}
x_{\text{precise}} &= \arg\min_{z \in X} \big[d(x, z) \text{ such that } \mathcal{I}(z) = \{\omega\} \text{ for some } \omega \in \mathcal{I}(x) \big]
\end{aligned}
\end{equation}
and $x_{\text{precise}}$ is the closest instance to $x$ for which the prediction is precise and included in the factual set-prediction $\mathcal{I}(x)$ (see Figure~\ref{fig:scenario_4}). This scenario is studied in \cite{zhangExplainableCautiousClassifiers2023}, where a branch-and-bound search algorithm is proposed to find the closest instance with a precise prediction included in the factual set-prediction.
\end{samepage}

\begin{examples}{$\mathcal{I}(z) = \{\text{flu}\}$ or $\mathcal{I}(z) = \{\text{asthma}\}$}{scenario-4}
Remember $\mathcal{I}(x) = \{\text{flu}, \text{asthma}\}$. We are looking for the smallest change to the patient's measurements $x$ for which the diagnosis becomes precisely either flu or asthma. The counterfactual example is then given by $x_{\text{precise}}$ such that $\mathcal{I}(x_{\text{precise}}) = \{\text{flu}\}$ or $\mathcal{I}(x_{\text{precise}}) = \{\text{asthma}\}$.

This helps resolve diagnostic ambiguity by revealing the minimal changes needed for a precise prediction, identifying the critical discriminative features.
\end{examples}

More generally, for any $n \leq |\mathcal{I}(x)|$, we could set $\mathcal{P}(B) \iff |B| < n \text{ and } B \subseteq \mathcal{I}(x)$ and obtain the counterfactual as the closest instance to $x$ for which the set-prediction has cardinality less than $n$ and is included in $\mathcal{I}(x)$. These counterfactuals reveal which predictions are first discarded as the instance is modified, illuminating the model's decision boundaries within the factual set-prediction.

\begin{figure}[p]
    \centering
    \includegraphics[width=0.7\textwidth]{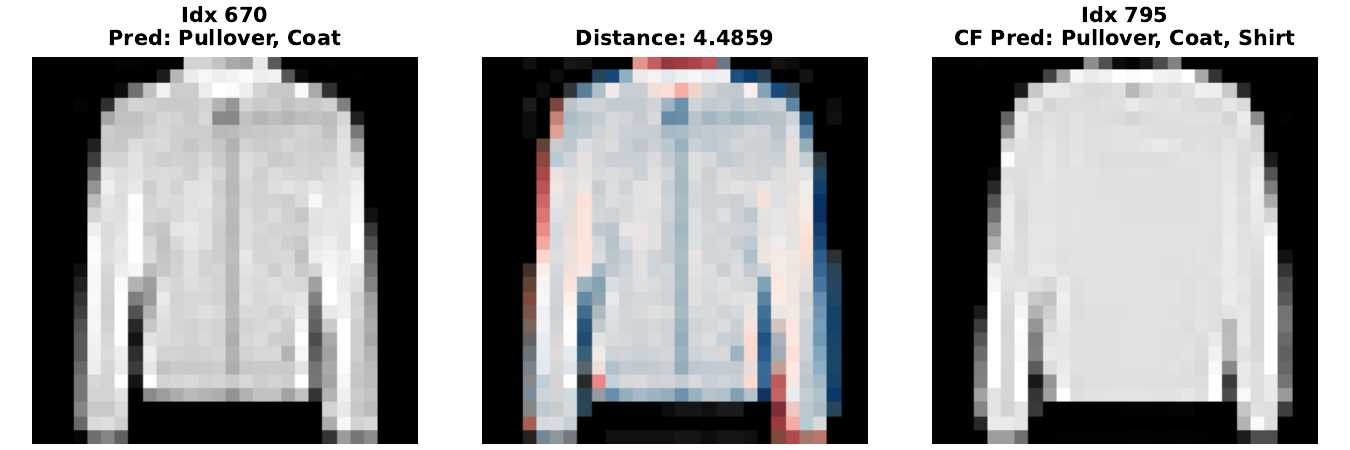}
    \caption{\small Counterfactual explanation under \textbf{Scenario~5}, closest instance to which the prediction strictly includes the factual set-prediction, for a set-valued classifier on Fashion MNIST. The original instance (left) has factual set-prediction $\{\text{Pullover}, \text{Coat}\}$, while the counterfactual instance (right) yields $\{\text{Pullover}, \text{Coat}, \text{Shirt}\}$. The difference map (center) highlights that the removal of details at the chest area makes the item more ambiguous, leading to the inclusion of shirt as a plausible class.}
    \label{fig:scenario_5}
\end{figure}

\begin{samepage}
\subsubsection{Scenario 5: Strict expansion of factual set-prediction}

If $|\mathcal{I}(x)| < |\Omega|$, let $\mathcal{P}(B) \iff \mathcal{I}(x) \subset B$. Then
\begin{equation}
\begin{aligned}
x_{\text{expand}} &= \arg\min_{z \in X} \big[d(x, z) \text{ such that } \mathcal{I}(x) \subset \mathcal{I}(z) \big]
\end{aligned}
\end{equation}
and $x_{\text{expand}}$ is the closest instance to $x$ for which the set-prediction strictly includes $\mathcal{I}(x)$ (see Figure~\ref{fig:scenario_5}). This scenario is useful to understand what changes would lead the classifier to become more cautious, i.e., to express greater uncertainty by adding plausible classs to its prediction.
\end{samepage}

\begin{examples}{$\mathcal{I}(z) \supset \{\text{flu}, \text{asthma}\}$}{scenario-5}
We are looking for the smallest change to the patient's measurements $x$ for which the diagnosis includes flu, asthma, and at least one other disease. The counterfactual example is then given by $x_{\text{expand}}$ such that $\mathcal{I}(x_{\text{expand}}) \supset \{\text{flu}, \text{asthma}\}$.

This helps identify which new classes the model would first consider plausible under slight modifications, revealing the model's uncertainty boundaries and addressing concerns about overconfident predictions.
\end{examples}

\begin{figure}[ht]
    \centering
    \includegraphics[width=0.7\textwidth]{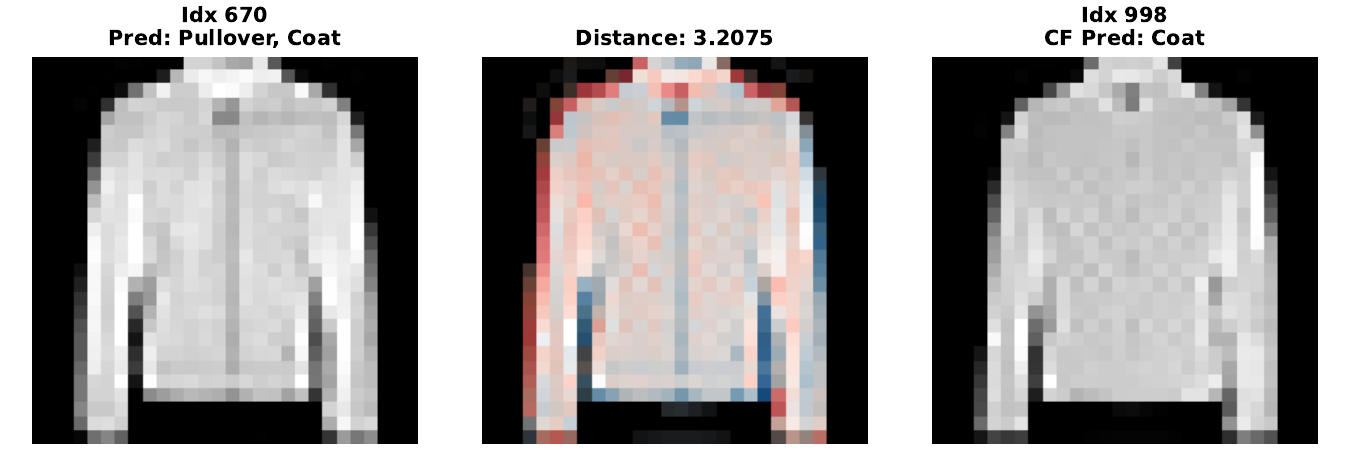}
    \caption{\small Counterfactual explanation under \textbf{Scenario~6} (different set-prediction) for a set-valued classifier on Fashion MNIST. The original instance (left) has factual set-prediction $\{\text{Pullover}, \text{Coat}\}$, while the counterfactual instance (right) yields $\{\text{Coat}\}$. The difference map (center) highlights that some very subtle changes in the texture of the item are sufficient to change the prediction. This suggests that the model is sensitive to texture details, at least when distinguishing between pullovers and coats.}
    \label{fig:scenario_6}
\end{figure}

\begin{samepage}
\subsubsection{Scenario 6: Different set-prediction}

Let $\mathcal{P}(B) \iff B \neq \mathcal{I}(x)$. Then
\begin{equation}
\begin{aligned}
x_{\text{diff}} &= \arg\min_{z \in X} \big[d(x, z) \text{ such that } \mathcal{I}(z) \neq \mathcal{I}(x) \big]
\end{aligned}
\end{equation}
and $x_{\text{diff}}$ is the closest instance to $x$ for which the set-prediction differs from $\mathcal{I}(x)$ (see Figure~\ref{fig:scenario_6}). 
\end{samepage}

\begin{examples}{$\mathcal{I}(z) \neq \{\text{flu}, \text{asthma}\}$}{scenario-6}
We are looking for the smallest change to the patient's measurements $x$ for which the diagnosis changes to any set different from $\{\text{flu}, \text{asthma}\}$. The counterfactual example is then given by $x_{\text{diff}}$ such that $\mathcal{I}(x_{\text{diff}}) \neq \{\text{flu}, \text{asthma}\}$.

This reveals the model's sensitivity to input changes and how robust the diagnosis is to small perturbations.
\end{examples}

\clearpage

\FloatBarrier

%% file: sections/adversarial.tex
\section{On Adversarial Examples}
\label{sec:adversarial}

Counterfactual explanations and adversarial examples are closely related concepts, often considered equivalent \cite{wachterCounterfactualExplanationsOpening2018}. However, \cite{freieslebenIntriguingRelationCounterfactual2022} offers a formal analysis that distinguishes them through the following argument:

\emph{``To evaluate this claim (that adversarial examples and counterfactuals are the same), imagine a model, e.g. an image classifier that, for all inputs for which a ground truth exists, assigns exactly this ground truth. Now, consider a particular prediction of this perfect algorithm. Via solving the optimization problem (...) we can generate counterfactuals. The CEs would be pointing to another input that receives a different assignment e.g. instead of the original image of a 3, it shows a 9 looking similar to that 3. However, the system cannot be fooled by a modified image because it is always correct. Therefore, no AEs exist in that case and none of the generated counterfactuals is an AE.''}

Based on this argument, adversarial examples of a point-prediction classifier $\mathcal{H}$ can be formally defined as a subset of counterfactuals. Let $g_t(x): \mathbb{X} \to \Omega$ be the \textbf{ground truth} function that assigns the true class to each instance $x \in \mathbb{X}$. An adversarial example for an instance $x$ is then defined as
\begin{equation}
    \label{eq:adv_point_pred}
x^{adv} = \arg\min_{z \in\mathbb{X}} \big[d(x, z) \text{ such that } \mathcal{H}(z) \neq \mathcal{H}(x) \text{ and } \mathcal{H}(z) \neq g_t(z) \big].
\end{equation} 

This definition crucially depends on the notion of ground truth. The key distinction from counterfactuals is that having $\mathcal{H}(z) = g_t(z)$ is problematic for adversarial examples, whereas it is acceptable or even desirable for counterfactuals. Good adversarial examples fool the model into making wrong predictions while imperceptibly changing the input, operating as optical illusions for ML systems \cite{elsayedAdversarialExamplesThat2018}. For this definition to be meaningful, one must accept the underlying assumption that $d$ captures perceptual similarity and that small changes in $d$ should not generally change the ground truth class, since minimal perceptual changes are not expected to alter the true evaluation of an instance. As in the counterfactual case, relaxing the minimality requirement can be useful \cite{freieslebenIntriguingRelationCounterfactual2022}.

\subsection{Adversarial examples for set-valued classifiers}

We now extend the notion of adversarial examples to set-valued classifiers by generalizing the requirements through predicates over set-predictions. Let $\mathcal{P}_{\mathcal{I}}, \mathcal{P}_{g_t}: 2^\Omega \to \{\top,\bot\}$ be predicates over set-predictions. Assume that $\mathcal{P}_{\mathcal{I}}$ is a foiled predicate for $x$ with respect to the factual set-prediction $\mathcal{I}(x)$, i.e., $\neg \mathcal{P}_{\mathcal{I}}(\mathcal{I}(x))$ holds. Assume also that, $\forall z \in \mathbb{X}$, $\neg \mathcal{P}_{g_t}(\{g_t(z)\})$ holds. An adversarial example for an instance $x$ is then defined as
\begin{equation}
    \label{eq:adv_set_valued}
x^{adv} = \arg\min_{z \in\mathbb{X}} \big[d(x, z) \text{ such that } \mathcal{P}_{\mathcal{I}}(\mathcal{I}(z)) \text{ and } \mathcal{P}_{g_t}(\{g_t(z)\}) \big].
\end{equation}

In many practical situations, it is reasonable to assume $g_t(x) \in \mathcal{I}(x)$, as designing an adversarial example for a set-valued classifier that already excludes the ground truth from its prediction would be less meaningful. Additionally, assuming $g_t(x) = g_t(z)$ is reasonable under the same perceptual similarity assumption discussed earlier. Under these assumptions, two interesting choices for the predicates arise:

\subsubsection{Possible Adversarial Examples}
\begin{figure}[ht]
    \centering
    \includegraphics[width=0.7\textwidth]{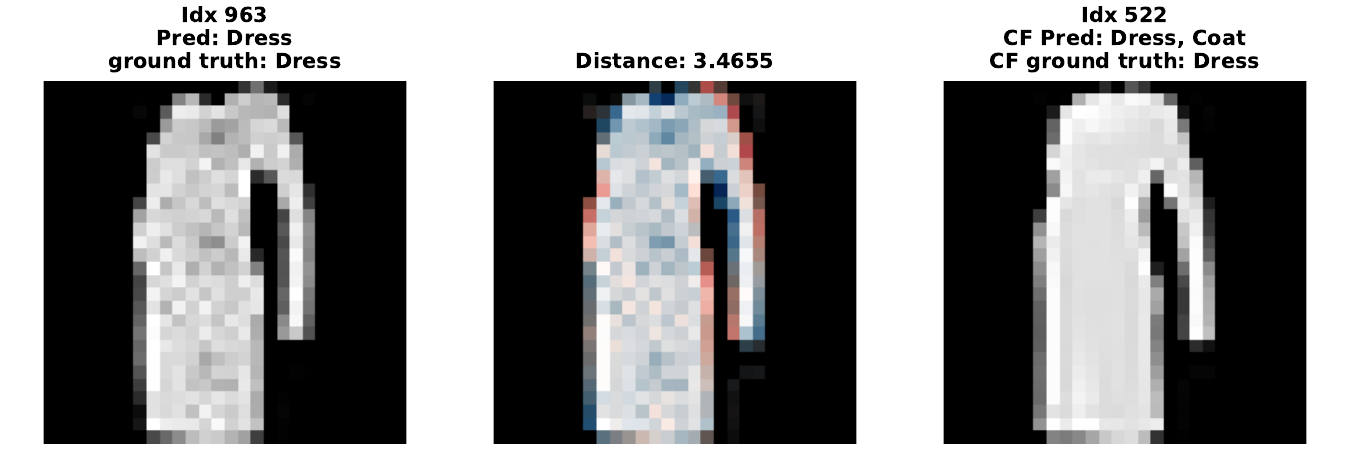}
    \caption{\small Possible adversarial example for a set-valued classifier on Fashion MNIST. The original instance (left) has factual set-prediction $\{\text{Dress}\}$ and ground truth Dress, while the adversarial instance (right) yields $\{\text{Dress}, \text{Coat}\}$ with ground truth Dress. The small change shown in the difference map (center) is sufficient to make the model consider an incorrect additional class as plausible.}
    \label{fig:adv_possible}
\end{figure}

The first choice generalizes the point-prediction classifier case. Setting $\mathcal{P}_{\mathcal{I}}(B) \iff \mathcal{P}_{g_t}(B) \iff B \neq \{g_t(z)\}$ in Definition \eqref{eq:adv_set_valued} recovers Definition \eqref{eq:adv_point_pred}. This choice positions adversarial examples as a subcase of Scenario~6 from Section~\ref{sec:counterfactual_explanations}, where the foiled predicate is based on the difference relation to the factual set-prediction and implies the possibility of error with respect to the ground truth. Formally,
\begin{equation}
x^{adv} = \arg\min_{z \in\mathbb{X}} \big[d(x, z) \text{ such that } \mathcal{I}(z) \neq \{g_t(z)\} \big].
\end{equation}
Figure~\ref{fig:adv_possible} illustrates a possible adversarial example for a set-valued classifier trained on Fashion MNIST. Possible adversarial examples can be seen as perturbations that induce the classifier to yield less informative predictions than it would for the original instance, thereby increasing uncertainty about the true class.

\subsubsection{Certain Adversarial Examples}
\begin{figure}[ht]
    \centering
    \includegraphics[width=0.7\textwidth]{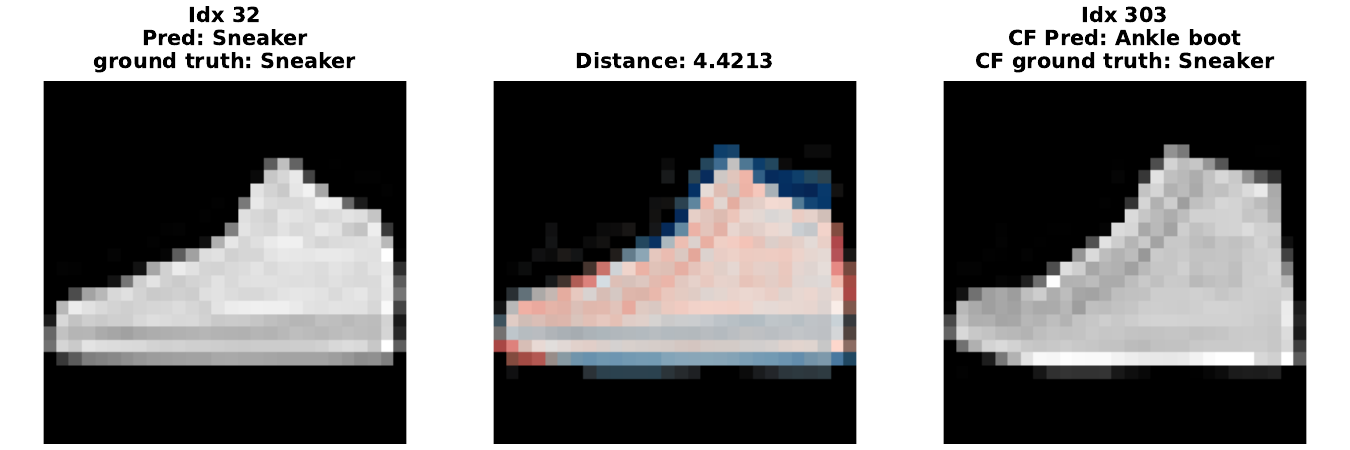}
    \caption{\small Certain adversarial example for a set-valued classifier on Fashion MNIST. The original instance (left) has factual set-prediction $\{\text{Sneaker}\}$ and ground truth Sneaker, while the adversarial instance (right) yields $\{\text{Ankle boot}\}$ with ground truth Sneaker. The small change shown in the difference map (center) is sufficient to ensure that the model makes a wrong prediction.}
    \label{fig:adv_certain}
\end{figure}

The second choice is a stricter variant where we set $\mathcal{P}_{\mathcal{I}}(B) \iff \mathcal{P}_{g_t}(B) \iff g_t(z) \notin B$. This requires the ground truth to be excluded from the set-prediction, ensuring a certain error. Formally,
\begin{equation}
x^{adv} = \arg\min_{z \in\mathbb{X}} \big[d(x, z) \text{ such that } g_t(z) \notin \mathcal{I}(z) \big].
\end{equation} 
Figure~\ref{fig:adv_certain} illustrates a certain adversarial example for a set-valued classifier trained on Fashion MNIST.

\FloatBarrier

%% file: sections/conclusion.tex
\section{Conclusion and Perspectives}
\label{sec:conclusion}

This paper introduced a general framework for counterfactual explanations tailored to set-valued classifiers. Unlike point-prediction classifiers, where counterfactual predictions are simply alternative classes, set-valued classifiers admit multiple meaningful contrastive questions for a given prediction. Our approach addresses this challenge by characterizing counterfactual explanations through foiled predicates, conditions that the factual set-prediction does not satisfy. This formulation provides the flexibility needed to capture various types of contrastive explanations within a unified framework.

The six counterfactual scenarios presented in this work, while illustrative, are not exhaustive. Logical combinations of the proposed predicates can yield new predicates tailored to specific applications. For instance, one could combine set relations with cardinality constraints to seek counterfactuals that are simultaneously more precise and include specific target classes. Alternatively, one could seek counterfactuals that exclude a particular sensitive class while remaining consistent with the factual prediction.

Furthermore, the adversarial examples defined in this work reveal that two distinct notions of robustness can be considered for set-valued classifiers. A classifier robust to possible adversarial examples exhibits robustness in the classical sense: small perturbations do not increase the possibility of error. In contrast, a classifier robust only to certain adversarial examples is somewhat less robust, as small perturbations may not guarantee misclassification but can still increase uncertainty about the true class.

A natural extension of this work involves more general frameworks for imprecise classification, such as \textbf{evidential theory} \cite{shaferMathematicalTheoryEvidence1976}. Extending our framework to evidential classifiers, which capture both epistemic and aleatoric uncertainty, would require (possibly fuzzy) predicates defined on mass functions rather than sets of classes. Two main paths can be envisioned: (i) adopting an underlying decision rule for all mass functions (e.g., strong dominance, as implicitly done when constructing prime implicants in \cite{willotPrimeImplicantsVersatile}), or (ii) defining predicates over sets to compare mass functions in terms of mean or expected satisfiability (as implemented through utilities in the decision tree construction of \cite{souzaExplainableEvidentialClustering2025}). Both approaches would reduce the problem of defining foiled predicates to the set-valued special case, thereby enabling counterfactual explanations and adversarial examples for evidential classifiers to be defined analogously to the present work.

In conclusion, as machine learning systems adopt set-valued predictions to better represent epistemic uncertainty, effective explanation methods become essential. By connecting contrastive explanations with imprecise classification, our framework advances transparent and trustworthy AI. Users gain insight into both model predictions and the reasons behind excluded alternatives, enabling multiple contrastive questions and diverse audit strategies. We hope this work will serve as a foundation for further research at the intersection of explainability, uncertainty quantification, and robust machine learning.